\documentclass[10pt,cameraready]{ieeeconf}

\usepackage{bm}
\usepackage{siunitx}
\robustify\bfseries
\usepackage{booktabs}
\usepackage{multirow}
\usepackage[capitalize,nameinlink]{cleveref}
\crefname{equation}{}{}
\Crefname{equation}{Equation}{Equations}

\title{Lock Settled Tokens: Accelerating Continuous Diffusion Language Models by Decoupling State Evolution from Recomputation}

\addauthor{Ya Zhang}{1,2}
\addauthor{Tong Lei}{1,2}
\addauthor{Yao Chen}{1,2}
\addauthor{Yonggang Che$^{\star}$\thanks{$^{\star}$Corresponding author: Yonggang Che (ygche@nudt.edu.cn).}}{1,2}
\addauthor{Chuanfu Xu}{1,2}
\addauthor{Haozhong Qiu}{1,2}
\addauthor{Yusong Tan}{1,2}

\addaffiliation{1}{Laboratory of Digitizing Software for Frontier Equipment, National University of Defense Technology, Changsha 410073, China}
\affiliationbreak
\addaffiliation{2}{National Key Laboratory of Parallel and Distributed Computing, College of Computer Science and Technology, National University of Defense Technology, Changsha 410073, China}

\begin{document}

\maketitle

\begin{figure*}[t]
  \centering
  \includegraphics[width=\textwidth]{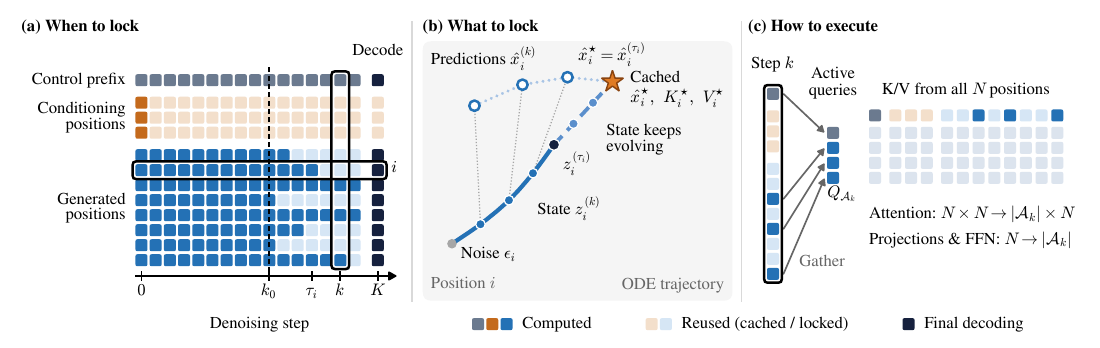}
  \caption{Overview of LST. (a) Computation and reuse of each position across denoising steps; from $k_0$ onward, a generated position switches from computation to reuse at its own locking time $\tau_i$. (b) For an ODE trajectory, the state of position $i$ keeps evolving under its stored prediction after locking. (c) At step $k$, only active positions issue queries, which attend to the retained K/V of all positions. The final decoding pass is separate.}
  \label{fig:overview}
\end{figure*}

\begin{abstract}
Continuous diffusion language models such as Embedded Language Flows (ELF) incur high inference cost by repeatedly processing the full sequence with a bidirectional Transformer. Since discrete tokens emerge only at the end of sampling, no observable signal indicates which computation can be reused. We find that first-step conditioning representations remain reusable in summarization, whereas generated positions stabilize at markedly different steps. We therefore propose Lock Settled Tokens (LST), a training-free method that decouples continuous state evolution from Transformer recomputation. LST reuses first-step conditioning representations, locks generated positions once their predictions stabilize, and packs remaining active positions; locked states bypass the Transformer yet keep evolving under the sampler. Across three ELF scales, LST raises OpenWebText throughput by 1.27$\times$--1.39$\times$ while lowering perplexity. On XSum, LST with sequence slicing reaches 5.26$\times$ the throughput of full recomputation and improves ROUGE-L from 27.59 to 28.12. LST also complements reduced-step sampling and accelerates speech-conditioned generation by 7.48$\times$--11.03$\times$.
\end{abstract}

\section{Introduction}
\label{sec:intro}

ELF~\cite{elf} is a flow-matching-based continuous diffusion language model that transforms Gaussian noise into clean text embeddings and defers discrete decisions until the end of sampling. This design lets all output positions evolve in parallel, at the cost of running a bidirectional Transformer over the full sequence at every denoising step. In conditional generation, the condition shares the sequence with the output, so a long source document is reprocessed at every step even when the output is short. ELF-S2T~\cite{elfs2t} retains the same denoising structure and conditions on projected speech features, extending ELF to speech recognition and translation; long acoustic conditions make this repeated computation even more pronounced.

Existing methods reduce this cost along two lines. Reducing the number of sampling steps saves one full network evaluation at a time and treats all positions alike, although a step matters differently for different positions. The other line reuses intermediate computation across steps. In masked diffusion models, the replacement of a mask by a token is an observable event that can guide caching decisions~\cite{dkvcache}, whereas generated positions in ELF remain continuous vectors until decoding and offer no such signal. Moreover, because of bidirectional attention, even the hidden representation of a fixed conditioning position changes as the output evolves. The key question is thus when each position can stop being recomputed, given that its continuous state must keep evolving.

We examine this question for conditioning and generated positions. For conditioning positions, we intervene on the attention inputs of source positions on XSum and find that first-step conditioning representations remain reusable throughout sampling (\cref{fig:reuse}(a)), raising ROUGE-L from 27.59 to 28.40. For generated positions, we track clean predictions on OpenWebText (OWT)~\cite{owt} under full recomputation and find that the step at which their relative change first falls below a calibrated threshold varies markedly across positions (\cref{fig:reuse}(b)). These observations indicate that different positions can stop being recomputed at different steps.

Building on these observations, we propose Lock Settled Tokens (LST; \cref{fig:overview}), which decouples continuous state evolution from Transformer recomputation. LST assigns each position its own locking time: conditioning positions lock after the first evaluation, and generated positions lock once their predictions first meet a stability criterion. Locking stops only the recomputation of a position; the sampler continues to advance its state with the stored clean prediction, and the position still provides context to others. LST further packs the remaining active positions, turning skipped computation into actual throughput gains.

Our main contributions are as follows.
\begin{itemize}
  \item We analyze position-level redundancy in ELF and find that conditioning representations remain reusable after the first step, whereas generated positions stabilize at different steps, providing a basis for position-wise reuse.
  \item We propose LST, a training-free framework that decouples continuous state evolution from Transformer recomputation. LST assigns each position its own locking time and restricts subsequent computation to packed active positions.
  \item We evaluate LST across three ELF scales and four tasks with text and speech inputs. LST improves throughput on all tasks while maintaining competitive generation quality, reaching 5.26$\times$ throughput on XSum with sequence slicing while also improving ROUGE-L. Moreover, LST can be combined with reduced-step sampling, yielding a further 19.7\%--22.2\% throughput gain at the same step count.
\end{itemize}

\section{Related work}
\label{sec:related}

\subsection{Continuous and discrete diffusion language models}
\label{ssec:rel_models}

Discrete diffusion defines transitions between categorical states~\cite{d3pm}. Among these models, masked diffusion iteratively replaces masks with tokens~\cite{mdlm,md4}, and each token remains unchanged once unmasked. Diffusion-LM~\cite{diffusionlm} and Plaid~\cite{plaid} instead model text in continuous embedding spaces, where no position is bound to a specific token before sampling ends. ELF~\cite{elf} applies flow matching~\cite{flowmatching} in such a space, and ELF-S2T~\cite{elfs2t} further conditions on projected features from a frozen Whisper encoder~\cite{whisper}. We study inference acceleration for continuous diffusion language models using these two models.

\subsection{Inference acceleration for diffusion models}
\label{ssec:rel_accel}

One line of work reduces the number of network evaluations. DDIM~\cite{ddim} and DPM-Solver~\cite{dpmsolver} complete sampling in fewer steps, and this idea can be further combined with parallel computation across trajectories~\cite{parachromo}. Concurrent work AdaELF~\cite{adaelf} monitors changes in clean predictions in ELF to stop sampling early for individual samples. These methods cut computation per step or per sample, whereas LST allocates computation per position within a trajectory and still advances every generated state to the scheduled endpoint. LST is therefore orthogonal to reduced-step sampling, and \cref{ssec:compare} shows that the two can be stacked for further acceleration.

Another line of work reuses intermediate computation across steps. DeepCache~\cite{deepcache} reuses U-Net features, while ToCa~\cite{toca} caches features token by token in diffusion Transformers based on attention-derived scores. In discrete diffusion language models, dKV-Cache~\cite{dkvcache} delays caching the K/V of a token until it is decoded, and dLLM-Cache~\cite{dllmcache} combines prompt caching with partial response updates guided by feature similarity. These methods decide when to reuse based on preset schedules, intermediate features or discrete decoding events, whereas LST relies on the stability of clean predictions, allowing it to make this decision for each position in continuous models that lack discrete events.

\section{Method}
\label{sec:method}

\subsection{Continuous sampling}
\label{ssec:sampling}

LST builds on the sampling process of ELF, which we briefly review here. ELF is trained on interpolants $z_t = t x + (1 - t)\epsilon$ between a sequence of clean embeddings $x$ and Gaussian noise $\epsilon$, and its network learns to predict clean embeddings from noisy states. At inference, the sampler starts from noise and performs $K$ denoising steps along an increasing time grid, indexed by $k = 0, \dots, K - 1$. At step $k$, the network produces a clean prediction $\hat{x}^{(k)}$ from the current state $z^{(k)}$, the time $t_k$ and an optional condition, and the sampler advances the state with the velocity
\begin{equation}
  \label{eq:velocity}
  v^{(k)} = \frac{\hat{x}^{(k)} - z^{(k)}}{1 - t_k}, \qquad t_k < 1.
\end{equation}
After sampling, the same network maps the final continuous sequence to discrete tokens.

We divide the positions of the sequence into the control prefix $\mathcal{P}$, conditioning positions $\mathcal{C}$ and generated positions $\mathcal{G}$. The prefix $\mathcal{P}$ carries sampling controls such as time, $\mathcal{C}$ holds a document or a projected audio sequence, and $\mathcal{G}$ corresponds to the output to be generated; $\mathcal{C}$ is empty for unconditional generation. Because the denoiser uses bidirectional attention, the representations of $\mathcal{C}$ change as $\mathcal{P}$ and $\mathcal{G}$ evolve, while the clean predictions of $\mathcal{G}$ change gradually as their states evolve.

\begin{figure}[t]
  \centering
  \includegraphics[width=\columnwidth]{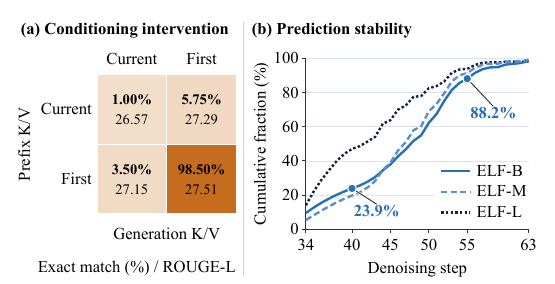}
  \caption{Position-wise reuse opportunities. (a) On 200 XSum articles with two seeds, output agreement with first-step conditioning reuse (bold) and ROUGE-L when the control-prefix and generated-position K/V read by conditioning queries take current or first-step values. (b) Fraction of generated positions that first cross the threshold by step $k$ on full OWT trajectories, relative to all positions before EOS.}
  \label{fig:reuse}
\end{figure}

\subsection{Observations}
\label{ssec:observations}

To determine when recomputation can be skipped, we examine in turn how changes in conditioning representations affect the generated output and when the predictions of generated positions stabilize.

\textbf{O1. First-step conditioning representations remain effective.} To identify where the representation changes come from when the condition is recomputed, we keep conditioning queries active and intervene separately on the two sources of K/V they read: the control-prefix K/V and the generated-position K/V each take either their current values or those recorded at step zero, while other queries retain their ordinary attention inputs. As shown in \cref{fig:reuse}(a), outputs closely match those of first-step conditioning reuse (98.5\%) only when both sources are fixed, and this combination also yields the highest ROUGE-L; fixing either source alone gives at most 5.75\% agreement. Conditioning representations thus change through interactions with both the control prefix and the generated positions, and first-step reuse freezes both interactions. Moreover, on the XSum test set, fixing the conditioning representations alone raises ROUGE-L from 27.59 to 28.40 (\cref{tab:ablation}(b)), indicating that this freezing does not harm generation quality.

\textbf{O2. Prediction stability varies across generated positions.} For a generated position $i$, we measure prediction stability by the relative change between consecutive clean predictions,
\begin{equation}
  \label{eq:relchange}
  r_i(k) = \frac{\lVert \hat{x}_i^{(k)} - \hat{x}_i^{(k-1)} \rVert_2}{\max\left(\lVert \hat{x}_i^{(k-1)} \rVert_2,\ \varepsilon\right)},
\end{equation}
where $\varepsilon > 0$ safeguards the denominator. From step $k_0$ onward, we record for each position the index of the first step at which $r_i(k)$ falls below a threshold $\theta$ on fully recomputed trajectories, without modifying them. As shown in \cref{fig:reuse}(b), the fraction of ELF-B positions that have crossed the threshold is only 23.9\% at step 40 and reaches 88.2\% only at step 55, and ELF-M and ELF-L show similarly spread crossing times. With a single locking step shared by all positions, choosing step 40 would cut off about three quarters of the positions while they are still changing, whereas choosing step 55 would keep recomputing positions that crossed the threshold earlier. Experiments in \cref{ssec:ablation} confirm this inference: at similar computational savings, position-wise locking yields better generation quality than uniform and random locking.

\subsection{Locking settled tokens}
\label{ssec:lst}

LST sets a locking time for each position based on the observations in \cref{ssec:observations}, reuses the computation of a position after it locks, and lets its state continue to evolve.

\textbf{When to lock.} The three types of positions follow different locking rules (\cref{fig:overview}(a)). The control prefix carries time information that changes at every step and stays active throughout. Following O1, conditioning positions lock after the first evaluation. A generated position is called settled and locked once its relative change first falls below a threshold $\theta$ after step $k_0$. Here $\theta$ is a quantile of the relative changes on calibration trajectories, with the median (q50) as our default (see \cref{ssec:setup}). The locking time of each position is thus
\begin{equation}
  \label{eq:locktime}
  \tau_i = \begin{cases} K, & i \in \mathcal{P}, \\ 0, & i \in \mathcal{C}, \\ \min\{k \ge k_0 : r_i(k) < \theta\}, & i \in \mathcal{G}, \end{cases}
\end{equation}
where the minimum ranges over denoising steps, with $\min \emptyset = K$, so that a position whose criterion never holds remains active throughout sampling. Position $i$ completes its last evaluation at step $\tau_i$ and skips computation from step $\tau_i + 1$.

\textbf{What to reuse.} At the locking step, LST retains the K/V of the position at every attention layer, so that active queries can still retrieve information from it in subsequent steps. For a generated position, LST also stores its clean prediction to drive the position's own state update. To describe the updates of active and locked positions uniformly, we denote the prediction used by the sampler at step $k$ as
\begin{equation}
  \label{eq:prediction}
  \widetilde{x}_i^{(k)} = \begin{cases} \hat{x}_i^{(k)}, & k \le \tau_i, \\ \hat{x}_i^{(\tau_i)}, & k > \tau_i, \end{cases}
\end{equation}
that is, the fresh prediction before locking and the stored prediction afterwards. Neither form of reuse requires another denoiser evaluation at the locked position.

\textbf{How to evolve after locking.} Taking an Euler step of the probability flow ODE as an example, with $\Delta t_k = t_{k+1} - t_k$, every generated position updates its state as
\begin{equation}
  \label{eq:euler}
  z_i^{(k+1)} = z_i^{(k)} + \frac{\Delta t_k}{1 - t_k}\left(\widetilde{x}_i^{(k)} - z_i^{(k)}\right).
\end{equation}
After locking, the target $\hat{x}_i^{(\tau_i)}$ is fixed, but the residual in \cref{eq:euler} still depends on the current state. Rearranging \cref{eq:euler} gives
\begin{equation}
  \label{eq:contraction}
  z_i^{(k+1)} - \hat{x}_i^{(\tau_i)} = \frac{1 - t_{k+1}}{1 - t_k}\left(z_i^{(k)} - \hat{x}_i^{(\tau_i)}\right).
\end{equation}
For increasing times up to one, the coefficient $(1 - t_{k+1})/(1 - t_k)$ is smaller than one, so each step contracts the state toward the stored prediction (\cref{fig:overview}(b)). Freezing $z_i$ would instead hold the residual at its locking-time value, and the state would no longer approach the target.

The same applies to stochastic sampling. Writing one sampling step that takes a prediction $x$ as input as $\mathcal{S}_k(z, x, \xi_k)$, where $\xi_k$ denotes the random draw of the sampler, LST updates the state as
\begin{equation}
  \label{eq:stochastic}
  z^{(k+1)} = \mathcal{S}_k\left(z^{(k)}, \widetilde{x}^{(k)}, \xi_k\right),
\end{equation}
that is, it replaces only the prediction with $\widetilde{x}^{(k)}$ and preserves the original noise injection and time grid. After sampling, the fully evolved sequence is decoded.

\subsection{Packed execution}
\label{ssec:packed}

Skipping positions yields no speedup if the implementation still runs dense Transformer computation over the full sequence. LST therefore computes at step $k$ only the positions in the active set
\begin{equation}
  \label{eq:activeset}
  \mathcal{A}_k = \mathcal{P} \cup \{\, i \in \mathcal{C} \cup \mathcal{G} : k \le \tau_i \,\}.
\end{equation}
Each position corresponds to a row of the hidden-state matrix, and we pack the active rows together with their original position indices and sample boundaries (\cref{fig:overview}(c)). At each layer, LST projects only the active rows and updates their K/V, then uses variable-length attention to pair each sample's queries with all of its retained K/V. A locked position issues no query, yet its key still participates in attention normalization, and it bypasses the feed-forward layers. After the last layer, LST evaluates the locking criterion on the GPU and assembles fresh and stored predictions for the sampler.

Let $N$ be the retained sequence length and $d$ the hidden width. The attention matrix products per layer drop from $O(N^2 d)$ to $O(|\mathcal{A}_k| N d)$, and the projections and feed-forward layers process only $|\mathcal{A}_k|$ rows. For fixed $N$, a lock at step $\tau_i < K$ removes $K - 1 - \tau_i$ query evaluations per layer, so the fraction of denoising rows saved is
\begin{equation}
  \label{eq:rowsaving}
  R_{\mathrm{row}} = \frac{1}{KN} \sum_{i=1}^{N} \max\left(0,\ K - 1 - \tau_i\right).
\end{equation}
This fraction excludes the final decoding pass. However, cache storage still scales with $N$ and gathering active rows introduces overhead, so $R_{\mathrm{row}}$ reflects only the reduction in computation, and actual speedups are given by the measured throughput in \cref{sec:experiments}.

The attention cost also depends on the retained length $N$. For document inputs of varying lengths, we group examples by length and slice away padding at the batch level to reduce $N$, which complements the reduction of $|\mathcal{A}_k|$ by locking (\cref{ssec:ablation}). The complete algorithm and implementation details are provided in Supplementary Material, Sec.~A.

\section{Experiments}
\label{sec:experiments}

\begin{table*}[t]
\centering
\caption{Results on text tasks at 64 steps, averaged over three seeds; the seed standard deviation of PPL is at most 0.30. XSum reports ROUGE-1 / 2 / L.}
\label{tab:main}
\begin{tabular}{lllccccccc}
  \toprule
  & & & \multicolumn{2}{c}{Quality} & \multicolumn{2}{c}{Entropy} & \multicolumn{2}{c}{Samples/s} & \\
  \cmidrule(lr){4-5}\cmidrule(lr){6-7}\cmidrule(lr){8-9}
  Task & ELF & Metric & Full & LST & Full & LST & Full & LST & Speedup \\
  \midrule
  OWT  & B & Gen.\ PPL $\downarrow$ & 19.28 & 18.93 & 5.0987 & 5.0991 & 4.88 & 6.42 & 1.32$\times$ \\
  OWT  & M & Gen.\ PPL $\downarrow$ & 21.75 & 20.43 & 5.1961 & 5.1888 & 1.67 & 2.13 & 1.27$\times$ \\
  OWT  & L & Gen.\ PPL $\downarrow$ & 24.49 & 22.81 & 5.3013 & 5.2977 & 0.81 & 1.13 & 1.39$\times$ \\
  \midrule
  XSum & B & ROUGE $\uparrow$ & 35.83 / 12.26 / 27.59 & 35.81 / 12.90 / 28.12 & --- & --- & 4.90 & 25.77 & 5.26$\times$ \\
  \bottomrule
\end{tabular}
\end{table*}

\subsection{Experimental setup}
\label{ssec:setup}

\textbf{Models and tasks.} We evaluate LST on four tasks with two model families. For text, we use ELF for unconditional generation on OWT at the B, M and L scales and for document summarization on XSum~\cite{xsum} at the B scale. For speech, we use ELF-S2T at the B and L scales for automatic speech recognition (ASR) on LibriSpeech test-clean~\cite{librispeech} and speech translation (ST) on CoVoST 2 De--En~\cite{covost2}. Our baseline is full recomputation (Full), which evaluates every position at every denoising step. The main text results average seeds 42, 43 and 44.

\textbf{Metrics.} For OWT, we generate 1,000 sequences of length 1,024 per seed, compute generative perplexity (PPL) by exponentiating the total negative log-likelihood divided by the number of valid scoring tokens, and measure diversity with token entropy and trigram repetition. For XSum, we score 7,712 summaries per seed and measure summary quality with ROUGE~\cite{rouge}. For speech, we measure recognition accuracy with word error rate (WER, \%) for ASR and translation quality with BLEU~\cite{bleu} for ST.

\textbf{Sampling.} Our default text runs use 64 steps, and LST starts locking from step $k_0 = 34$. On OWT, Full and LST use the same stochastic sampler with noise parameter $\gamma = 1$ and self-conditioning guidance scale 3. Speech runs use 128 steps and start locking from step $k_0 = 68$.

\textbf{Threshold calibration.} For each OWT scale, we run full recomputation on 32 development sequences disjoint from evaluation, pool the relative changes in \cref{eq:relchange} over all positions and steps 34 through 63, and take a quantile of this distribution as the threshold, which remains fixed across evaluation seeds. The median thresholds for B, M and L are 0.05483, 0.03179 and 0.01783, respectively, and XSum uses 0.01537. The reduced-step settings in \cref{ssec:compare} are recalibrated on their own sampling grids with the same procedure.

\textbf{Timing.} We measure synchronized throughput on NVIDIA A800 GPUs at batch size 32, including the cost of selecting active positions, packing queries and updating caches. For both text tasks, we take the median of seven runs per seed, with OWT timed on a fixed batch for each seed. XSum timing covers batch preparation, initialization, encoding, denoising and final decoding, excluding metric computation. Speech tasks are timed separately on mixed-length batches. Each speedup is the ratio of the samples per second of LST to that of Full within the same timing run, averaged as paired ratios across seeds. Full details of datasets, metric computation and the timing protocol are provided in Supplementary Material, Sec.~B.

\subsection{Main results on text tasks}
\label{ssec:main}

\cref{tab:main} summarizes the results of the two text tasks at 64 steps. On OWT, LST raises throughput to 1.32$\times$, 1.27$\times$ and 1.39$\times$ that of Full at the B, M and L scales, respectively, while reducing PPL by 0.35, 1.32 and 1.68. Token entropy changes by less than 0.008 and trigram repetition by less than 0.002 at every scale, indicating that generation diversity is largely preserved.

On XSum, LST reaches 5.26$\times$ the throughput of Full while improving ROUGE-2 and ROUGE-L by 0.64 and 0.53, respectively. This speedup combines conditioning reuse, sequence slicing and generated-position locking, and \cref{ssec:ablation} quantifies the contribution of each. Grouped further by document length, LST achieves speedups of 6.05$\times$, 5.38$\times$ and 4.56$\times$ on short, medium and long documents, respectively, indicating that its acceleration is not limited to a particular input length.

\subsection{Comparison with fewer steps and adapted caching}
\label{ssec:compare}

\begin{figure}[t]
  \centering
  \includegraphics[width=\columnwidth]{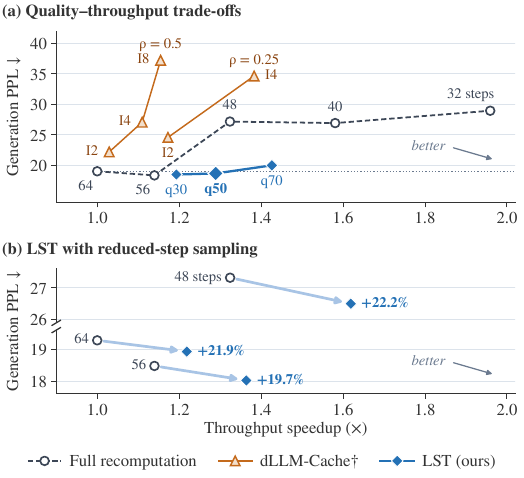}
  \caption{Results of ELF-B on OWT. (a) Parameter sweep with seed 42, where $I$ denotes the refresh interval of dLLM-Cache$^\dagger$ and $\rho$ its update fraction; the out-of-range setting ($I = 8$, $\rho = 0.25$) reaches PPL 61.43 at 1.52$\times$. (b) Mean over three seeds; arrows connect Full and LST at the same step count. Each panel uses its own 64-step Full timing as the speedup reference.}
  \label{fig:tradeoff}
\end{figure}

\textbf{Quality--throughput trade-offs.} \cref{fig:tradeoff}(a) compares three ways to reduce computation on ELF-B with seed 42: reducing the number of Full steps from 64 to 32, sweeping the refresh interval and update fraction of dLLM-Cache~\cite{dllmcache} adapted to ELF (denoted dLLM-Cache$^\dagger$ to distinguish it from the original discrete-model implementation), and varying the calibration quantile of LST.

At similar speedups, LST achieves the lowest PPL among the three. LST with q50 reaches PPL 18.69 at 1.29$\times$, whereas Full with 48 steps rises to 27.20 at 1.32$\times$ and dLLM-Cache$^\dagger$ with refresh interval four and update fraction 0.25 reaches 34.66 at 1.38$\times$. The effect of reducing steps on quality is non-monotonic: Full with 56 steps yields 18.38 at 1.14$\times$, slightly better than 19.05 at 64 steps, but with limited acceleration. In contrast, varying the quantile lets LST trade speed for quality smoothly between 1.19$\times$ and 1.43$\times$, with PPL rising from 18.52 to 20.02.

On XSum, LST approaches the speedup of eight-step Full without reducing the number of sampling steps. Reducing Full to eight steps yields a 5.80$\times$ speedup with a ROUGE-L of 26.38, and dLLM-Cache$^\dagger$ reaches a ROUGE-L of 28.50 at 1.66$\times$ (Supplementary Section D). LST reaches 5.26$\times$ with 64 steps and a ROUGE-L of 28.12, 1.74 points higher than eight-step Full.

\textbf{Combining LST with fewer steps.} LST is orthogonal to reduced-step sampling, and the two can be stacked. We repeat the comparison with three seeds in a separate timing environment (\cref{fig:tradeoff}(b)), using $(k_0, \theta) = (30, 0.05764)$ and $(26, 0.02808)$ for 56 and 48 steps, respectively. At 64, 56, and 48 steps, LST adds 21.9\%, 19.7\%, and 22.2\% throughput over Full with the same number of steps, and at 48 steps it also reduces PPL from 27.32 to 26.50. Compared with Full at fewer steps, LST with 56 steps achieves PPL 18.02 at 1.364$\times$ relative to Full-64, outperforming Full with 48 steps (1.324$\times$, PPL 27.32) in both speed and quality.

\subsection{Ablation studies}
\label{ssec:ablation}

\textbf{State evolution.} \cref{tab:ablation}(a) first isolates the role of advancing the state after locking. The freeze-state control replays the locking schedule of LST but holds each locked position's state at its value at the locking step. It saves the same estimated matrix FLOPs as LST (24.83\%), yet PPL rises from 18.69 to 344.29, indicating that the states of locked positions must keep evolving with the sampler. Conversely, caching only the predictions while retaining all network computation yields PPL 19.29, close to 19.05 for Full, but saves no computation. Driving state updates with stored predictions therefore has little effect on quality, and the savings come from skipping recomputation at locked positions.

\textbf{Locking policy.} To test observation O2 in \cref{ssec:observations}, we compare locking policies at similar estimated savings. Locking randomly selected positions (24.83\%) gives PPL 24.66, and locking all generated positions uniformly at step 48 (24.27\%) gives 20.23, whereas adaptive locking (24.83\%) achieves 18.69. Relative to adaptive locking, the two controls raise PPL by 5.97 and 1.53, with paired bootstrap intervals over sample IDs of [5.78, 6.16] and [1.46, 1.61] on seed 42. This indicates that both which positions are locked and when they are locked affect generation quality. Allowing adaptive locking to start at step 16 raises the savings to 61.86\% but increases PPL to 24.82, indicating that locking should not start too early.

\begin{table}[t]
\centering
\caption{Ablations. (a) OWT-B with seed 42. Saved denotes the estimated matrix FLOPs saved relative to Full, including the main matrix operations and final decoding but excluding cache traffic and indexing. Asterisks indicate offline reference schedules. (b) Contributions of each component to throughput and ROUGE-L on XSum, with speedup relative to Full. Slice only is timed in a reconstructed environment.}
\label{tab:ablation}
\begin{tabular}{lccc}
  \toprule
  (a) OWT-B & Saved & PPL $\downarrow$ & Entropy \\
  \midrule
  Full                     & 0.00\%  & 19.05          & 5.0913 \\
  Freeze state $z$*        & 24.83\% & 344.29         & 5.4406 \\
  Prediction only*         & 0.00\%  & 19.29          & 5.1028 \\
  Random locking*          & 24.83\% & 24.66          & 5.1250 \\
  Uniform locking (step 48) & 24.27\% & 20.23         & 5.1041 \\
  Early start ($k_0 = 16$) & 61.86\% & 24.82          & 4.6854 \\
  LST                      & 24.83\% & \textbf{18.69} & 5.0922 \\
  \midrule
  (b) XSum & R-L $\uparrow$ & Docs/s & Speedup \\
  \midrule
  Full          & 27.59          & 4.90  & 1.00$\times$ \\
  First only    & \textbf{28.40} & 7.70  & 1.57$\times$ \\
  Slice only    & 27.42          & 8.23  & 1.68$\times$ \\
  First + Slice & 28.09          & 22.15 & 4.52$\times$ \\
  Full LST      & 28.12          & 25.77 & \textbf{5.26}$\times$ \\
  \bottomrule
\end{tabular}
\end{table}

\textbf{Sources of the XSum speedup.} \cref{tab:ablation}(b) decomposes the XSum speedup into its components. First-step conditioning reuse alone yields 1.57$\times$, sequence slicing alone yields 1.68$\times$, and their combination reaches 4.52$\times$. The former removes source-document positions from query computation after the first step, while the latter shortens the key sequence read by the remaining queries, so the two act on different dimensions of attention (\cref{ssec:packed}). Adding generated-position locking and packed execution raises throughput from 22.15 to 25.77 articles per second, a further 16.3\%, while ROUGE-L changes from 28.09 to 28.12. Among all configurations, first-step reuse alone gives the highest ROUGE-L (28.40), and full LST gives the highest throughput. Grouped by document length, locking and packing add 15.3\%, 16.9\%, and 16.7\% for short, medium, and long inputs, respectively, which varies little with length; the length dependence of the overall speedup in \cref{ssec:main} therefore comes mainly from conditioning reuse and slicing.

\subsection{Results on speech tasks}
\label{ssec:speech}

\cref{tab:speech} summarizes the results of ASR on LibriSpeech test-clean and ST on CoVoST 2 De--En. To separate the effect of LST from differences in the attention backend, we use Full with the same FlashAttention backend~\cite{flashattention} (Flash) as the main baseline. Relative to Flash, LST increases throughput by 7.48$\times$--11.03$\times$; relative to the original implementation (Orig.), the speedup is 20.07$\times$--22.04$\times$. As on XSum (\cref{ssec:ablation}), the long acoustic conditions require no recomputation after the first step and thus offer substantial reuse, and locking generated positions adds 11\%--36\% throughput over first-step conditioning reuse alone (Supplementary Section E). In terms of quality, relative to Flash, WER increases by 0.07 percentage points on B and decreases by 0.12 percentage points on L for ASR, while BLEU decreases by 0.45 and 0.87 on B and L, respectively, for ST. LST thus maintains quality comparable to Flash on ASR, while incurring some BLEU loss on ST.

\begin{table}[t]
\centering
\caption{Speech task results at 128 steps. WER (\%) is reported for ASR and BLEU for ST. Flash denotes Full with the same FlashAttention backend as LST, and Orig.\ denotes the original implementation.}
\label{tab:speech}
\begin{tabular}{llccccc}
  \toprule
  & & \multicolumn{3}{c}{Quality} & \multicolumn{2}{c}{Speedup} \\
  \cmidrule(lr){3-5}\cmidrule(lr){6-7}
  Task & Size & Orig. & Flash & LST & Flash & Orig. \\
  \midrule
  ASR & B & 9.17  & 9.22  & 9.29  & 7.48$\times$  & 20.07$\times$ \\
  ASR & L & 5.13  & 5.10  & 4.98  & 10.97$\times$ & 21.92$\times$ \\
  ST  & B & 25.34 & 25.32 & 24.87 & 7.62$\times$  & 20.48$\times$ \\
  ST  & L & 28.40 & 28.38 & 27.51 & 11.03$\times$ & 22.04$\times$ \\
  \bottomrule
\end{tabular}
\end{table}

\section{Conclusion}
\label{sec:conclusion}

This paper shows that, in continuous diffusion language models, whether to recompute a position and whether to advance its state can be decided separately: recomputation can stop once a position's prediction settles, while its state must keep evolving with the sampler. Building on this, LST uses prediction stability as the locking criterion and reduces per-step computation without modifying the model or requiring training. Our experiments support this conclusion at two levels. Mechanistically, freezing the states of locked positions severely degrades generation quality, and deciding the locking time adaptively for each position outperforms random and uniform locking. In scope, the speedup of LST holds across unconditional generation, document summarization, and speech tasks, and stacks with reduced-step sampling. Currently, a locked position is never recomputed. Future work will investigate detecting positions whose predictions change after locking and selectively refreshing them, to further reduce the quality loss on tasks such as ST.


\bibliographystyle{IEEEtran}
\bibliography{refs}

\end{document}